\documentclass[10pt,twocolumn,letterpaper]{article}

\usepackage[pagenumbers]{wacv}              

\usepackage{booktabs}
\usepackage{multirow}
\usepackage{graphicx}
\usepackage{amsmath}
\usepackage{placeins} 

\definecolor{wacvblue}{rgb}{0.21,0.49,0.74}
\usepackage[pagebackref,breaklinks,colorlinks,allcolors=wacvblue]{hyperref}

\def\wacvPaperID{2581} 
\def\confName{WACV}
\def\confYear{2027}

\title{PAMR: Precedence-Aware Mode Repair for Multimodal Trajectory Forecasting}

\author{
Amirreza M. Shebly \qquad Ehsan Garaaghaji \qquad Doruk \"Oner\\
NeuraVision Lab, Department of Computer Engineering, Bilkent University, Ankara, T\"urkiye\\
{\tt\small \{amirreza,ehsan.garaaghaji,doruk.oner\}@bilkent.edu.tr}
}

\begin{document}
\maketitle

\begin{abstract}
Multimodal trajectory forecasting models generate multiple future hypotheses and are typically evaluated through geometric displacement or endpoint errors. In interactive driving, however, an important source of uncertainty is ordinal: which agent enters a shared conflict zone first. We formalize this uncertainty as a precedence relation over agent--zone entry events and introduce three diagnostics that make it measurable: precedence coverage, order-collapse rate, and bad-winner selection. Across four widely used datasets and multiple forecasting model families, we find that learned \(K\)-mode predictors fail in all three aspects. First, they often fail to include the ground-truth precedence relation among their predicted modes. Second, their modes frequently collapse to redundant interaction orders despite being geometrically diverse. Third, even when a correct-order mode is present, the selected mode can still realize the wrong precedence. We propose PAMR, a Precedence-Aware Mode Repair pipeline that operates post-hoc on frozen multimodal predictors. PAMR has two stages. PAMR-Warp re-times base modes via a monotonic time-warp to generate precedence-targeted candidates. PAMR-Select then estimates the precedence from agent context and selects an order-consistent mode from the augmented pool of base and refined candidates. Across all four datasets, PAMR improves precedence coverage, lowers order-collapse rate, and reduces bad-winner selection while preserving geometric accuracy. Code will be released upon acceptance.
\end{abstract}

\begin{figure*}[t]
\centering
\includegraphics[width=0.9\textwidth]{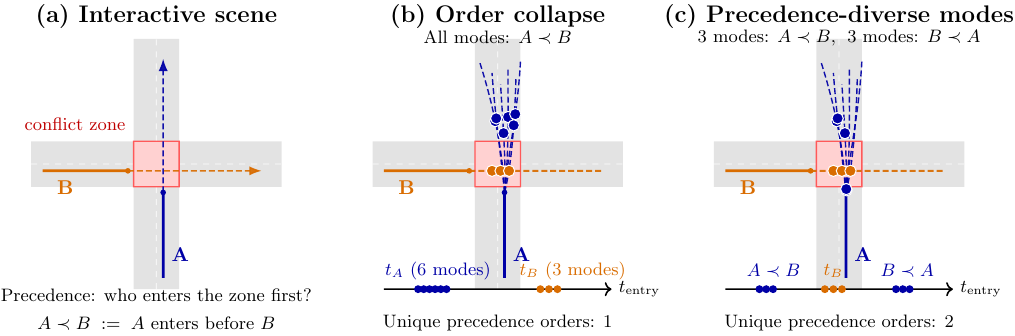}
\caption{\textbf{Order collapse in multimodal trajectory forecasting.}
In interactive scenes, geometrically distinct trajectory modes can
still encode the same precedence relation over a shared conflict zone.
In \textbf{(b)}, all predicted modes place agent $A$ before agent $B$,
yielding only one unique precedence order despite visible geometric
diversity. In \textbf{(c)}, a precedence-diverse mode set covers both
$A \prec B$ and $B \prec A$, illustrating that geometric diversity
alone does not guarantee ordinal diversity.}
\label{fig:order-collapse}
\end{figure*}

\section{Introduction}
\label{sec:intro}
Multimodal trajectory forecasters are a standard component of
autonomous-driving prediction stacks~\cite{huang2022survey}.
Given an agent's recent history and surrounding context, they emit
\(K\) candidate future trajectories with associated
probabilities~\cite{cui2019multimodal, pmlr-v100-chai20a}, and are still primarily
evaluated through geometric measures of how well those modes cover
plausible future positions: minimum-of-\(K\) displacement error and
miss rate~\cite{gupta2018social, chang2019argoverse}. These metrics are central to
large-scale forecasting benchmarks such as Argoverse~2 ~\cite{wilson2021argoverse} and Waymo Open
Motion~\cite{ettinger2021large}, and have driven sustained progress in
scene encoding, multi-agent reasoning, and architectural
design~\cite{gao2020vectornet, liang2020learning, wayformer, ngiam2022scene}. They
remain the dominant lens through which prediction quality is reported
and compared.

In interactive driving, however, geometric coverage of positions is not the same as coverage of everything that matters for planning.
A planner entering an intersection or merging into a roundabout is not asking only where the other agent might be; it must also infer who commits to the shared interaction first, since this order conditions subsequent yield, gap-selection, and merge decisions.

This dimension of uncertainty is ordinal:
it lives over a discrete partial order of conflict zone-entry events rather than
over continuous position distributions. Two predicted futures may be
geometrically distinct yet imply the same who-goes-first answer, and two
futures may be geometrically close yet imply opposite answers.
Standard displacement-based metrics measure how the modes are geometrically
arranged; they say nothing about what those modes jointly imply about
ordering.

This ordinal uncertainty is important because shared-space interactions often admit multiple plausible precedence outcomes. A merging vehicle may proceed before another agent or yield behind it, and an oncoming agent may enter the conflict zone or wait. A forecast that assigns its modes to only one such ordering therefore gives an incomplete account of the interaction: it may appear diverse in geometry while omitting the alternative precedence relations that define how the agents coordinate. Precedence diversity is thus a decision-relevant complement to geometric diversity, asking whether the mode set covers the plausible who-goes-first structure of the scene rather than only the plausible future positions.

Across multiple forecasting families and datasets, the \(K\) modes
produced by current multimodal predictors can be geometrically
diverse ~\cite{lee2017desire, pmlr-v100-chai20a, yuan2020dlow} while remaining
weakly informative about interaction order. To measure this hidden
ordinal structure, we formalize precedence over agent--zone entry events
as a discrete relation alongside the continuous trajectory output. This
leads to three complementary diagnostics. Precedence coverage asks
whether the mode set contains the ground-truth ordering at all.
Order-collapse rate measures whether geometrically distinct modes
collapse to a single who-goes-first relation, leaving alternative
precedence relations unrepresented. Bad-winner selection asks whether
the selected mode realizes the wrong order. Together, these diagnostics expose interaction-level
failures that displacement-based metrics cannot capture.

We propose \textbf{PAMR}, Precedence-Aware Mode Repair, a post-hoc pipeline that repairs precedence on frozen multimodal predictors without retraining them. PAMR composes two stages in sequence. \textbf{PAMR-Warp}, the candidate generator, takes the
base pair set and, for each of the three pairwise precedence labels between an interacting pair---$A\prec B$, $B\prec A$, and simultaneous
entry---differentiably re-times a selected base mode pair via a monotonic time-warp so that the refined mode
realizes that target order, producing three precedence-targeted candidates. \textbf{PAMR-Select}, an order-aware selector, estimates the precedence from agent context with a scene-transformer over agent nodes, then picks from the augmented pool of base and repaired candidates (base modes plus \textbf{PAMR-Warp}'s generated candidates) a candidate whose realized precedence agrees with
that estimate. The pipeline runs on every interactive pair. PAMR is architecture-agnostic and lightweight: the two stages together
add roughly $0.8$M trainable parameters while the base predictor remains frozen. It operates
downstream of any multimodal forecaster with identity-preserving
outputs, and adds no constraint on how the base predictor was trained. PAMR-Select can expose an auditable,
discrete yield-related signal to downstream planning-coupled prediction
stacks ~\cite{hu2023planning, jiang2023vad} surfacing the ordinal decision
space rather than asking the planner to re-derive it from a continuous
mode distribution. This paper therefore makes four contributions:
\begin{itemize}
\item identifies ordinal failure in multimodal trajectory forecasting,
showing that geometrically diverse modes can be ordinally redundant, miss the ground-truth interaction order, or assign low confidence to correct-order candidates, all while remaining hidden from
standard displacement-based evaluation;

\item formalizes precedence as a discrete structure over trajectory modes and introduces three architecture-independent diagnostics: precedence coverage, order-collapse rate, and bad-winner
selection;

\item proposes \textbf{PAMR}, a lightweight post-hoc repair pipeline for frozen multimodal forecasters. PAMR augments the base mode set with
precedence-targeted refinements and selects an order-consistent candidate without retraining the base predictor or tuning dataset-specific model parameters;

\item demonstrates PAMR across Argoverse~1~\cite{chang2019argoverse}, Argoverse~2~\cite{wilson2021argoverse}, nuScenes~\cite{caesar2020nuscenes}, and
Waymo Open Motion~\cite{ettinger2021large} using multiple base forecasting architectures, improving precedence coverage, lowering order-collapse rate, and reducing bad-winner selection, while preserving geometric accuracy.
\end{itemize}

\section{Related Work}
\label{sec:related}

\subsection{Multimodal trajectory forecasting}

Modern trajectory forecasters produce \(K\) candidate futures from
vectorized scene context, and are evaluated extensively on the
Argoverse~\cite{chang2019argoverse, wilson2021argoverse}, nuScenes~\cite{caesar2020nuscenes} and
Waymo Open Motion~\cite{ettinger2021large} benchmarks. Vectorized and lane-graph
encoders~\cite{gao2020vectornet,liang2020learning} established
map-centric forecasting from agent histories and HD maps. Subsequent
transformer-based scene encoders broadened multi-agent context
modeling ~\cite{laformer, zhou2022hivt, liu2021multimodal, ngiam2022scene, zhang2024simpl}, while query-, anchor-, and token-based decoders introduced more expressive multimodal
heads ~\cite{zhou2306qcnext, seff2023motionlm, shi2022motion}. Most of these models
emit \(K\) weighted candidate trajectories per target agent, typically
trained under winner-takes-all or mixture-density
losses~\cite{gupta2018social, pmlr-v100-chai20a}. PAMR is designed to
operate downstream of this entire family. It modifies neither the
encoder nor the training objective, and assumes only that the base
predictor emits \(K\) identity-preserving mode trajectories.

\subsection{Mode coverage, diversity, and collapse}

A long line of work has observed that \(K\)-mode predictors trained
with winner-takes-all objectives tend to underuse their mode budget,
with several modes collapsing onto similar
futures~\cite{makansi2019overcoming}. Diversity-oriented
methods such as DLow~\cite{yuan2020dlow}, PECNet~\cite{mangalam2020not}, and
Y-net~\cite{mangalam2021goals} address this by injecting structured noise or
conditioning on endpoint distributions, while generative trajectory
models such as DESIRE~\cite{lee2017desire},
Trajectron++~\cite{salzmann2020trajectron++}, and
AgentFormer~\cite{yuan2021agentformer} sample from latent multi-agent
distributions. These methods broaden geometric coverage: modes
occupy more of the plausible position envelope. Order collapse, as we
define it, is a distinct failure on the ordinal interaction axis. Even
predictors with high geometric diversity may produce modes that
uniformly agree on a single interaction order. Geometric diversity is
necessary but not sufficient for ordinal coverage, and existing
diversity-promoting techniques do not target the ordinal axis directly.

\subsection{Interaction-aware and joint prediction}

Interaction has been modeled at multiple granularities, from social
pooling~\cite{alahi2016social, gupta2018social} to graph and
attention~\cite{salzmann2020trajectron++, yuan2021agentformer} to factorized joint
distributions over multiple
agents~\cite{ngiam2022scene,shi2022motion,seff2023motionlm,zhou2306qcnext}.
M2I~\cite{sun2022m2i} and FJMP~\cite{rowe2023fjmp} introduce interaction
typing and marginal-conditional factorizations that model how one
agent's future constrains another's.
Their pass/yield or influencer/reactor relations are based
on relative arrival times at conflict regions and are therefore closely
related to precedence. M2I factorizes pairwise prediction using this relation,
while FJMP extends it to a directed acyclic interaction graph whose partial
ordering governs conditional decoding. At inference, both commit to a single
predicted interaction structure that conditions the multimodal prediction.
PAMR instead evaluates precedence for each candidate mode and across the emitted mode set, treating it as an explicit structural property of multimodal predictions rather than a latent interaction structure used to condition generation. This enables model-agnostic diagnosis and post-hoc repair of precedence diversity and selection without modifying or retraining the underlying predictor. PAMR additionally admits a tie between conflicting agents, distinct from the non-interaction state in these graph formulations.

GameFormer~\cite{huang2023gameformer}
instead casts interactive prediction as level-(k) reasoning. These
methods produce interaction-aware joint distributions, and several show
that joint prediction reduces inconsistent outcomes such as overlapping
or colliding modes. Our work is complementary. Rather than modifying
how interaction is encoded during training, we treat the emitted
(K)-mode trajectory set of any such predictor as fixed and ask
whether it covers the discrete precedence structure implicit in the
scene. To our knowledge, no existing method evaluates precedence
coverage as an explicit diagnostic, or repairs it post-hoc.

\subsection{Braid-based interaction modeling}
Braid theory~\cite{artin1947theory} represents multiple paths
as strands whose crossings capture their relative topological organization.
This idea has been adapted to road traffic to compactly describe interaction
patterns such as crossing, merging, and overtaking~\cite{mavrogiannis2022analyzing}.
More recent works incorporate braid-derived structure into learning-based
forecasting: BeTop~\cite{liu2024reasoning} predicts behavioral topology to guide
joint prediction and planning, SRefiner~\cite{xiao2025srefiner} replaces discrete
crossings with continuous soft-braid features for trajectory refinement, and
braid-crossing classes have also been used as mode-specific auxiliary supervision
for joint forecasting~\cite{AzevedoBraid}. These approaches use braid-derived
topology primarily as a representation or supervision signal for producing more
interaction-aware trajectories. PAMR addresses a complementary question: whether
an already-emitted multimodal prediction set spans distinct conflict-zone
precedence outcomes and assigns appropriate preference among them. PAMR therefore
introduces precedence-specific diagnostics and repair while keeping the
base forecaster frozen.

\subsection{Multi-stage forecasting and post-hoc adapters}

A parallel line of work casts forecasting as a two-stage process that
separates candidate proposal from selection, completion, or refinement.
Anchor-based methods~\cite{phan2020covernet,pmlr-v100-chai20a} re-rank a
fixed mode bank against scene features, while goal-based predictors
such as TNT~\cite{zhao2021tnt} classify over a set of target candidates
and complete trajectories conditioned on the selected target.
Refinement frameworks such as SmartRefine~\cite{zhou2024smartrefine}
introduce scene-conditioned correction stages, typically trained
jointly with the base predictor. PAMR shares this two-stage framing but
differs in two ways. First, PAMR is strictly post-hoc: the base
predictor is fully frozen, with no retraining, no architectural
intervention, and no joint optimization. Second, PAMR targets a
specific semantic failure (precedence), rather than tightening
geometric fit to the ground-truth trajectory.

\subsection{Time warping and trajectory deformation}

PAMR-Warp re-times a candidate trajectory along a monotonic warp to
shift its arrival at a shared conflict zone. Monotonic time warps are a classical tool for sequence alignment, originating in speech recognition and signal processing~\cite{1163055} and later extended to
differentiable~\cite{pmlr-v70-cuturi17a} and derivative-based~\cite{Keogh2001DerivativeDT} variants for time-series analysis, where they serve primarily as a similarity measure for matching and alignment. PAMR repurposes this: rather than measuring alignment, it applies the warp as an inference-time deformation operator that retargets the ordinal content of predicted modes.

\subsection{Evaluation beyond displacement}

Standard forecasting benchmarks evaluate \(K\)-mode outputs through
minimum-of-\(K\) displacement (minADE, minFDE), miss rate, and
probability-weighted variants such as brier-minFDE on
Argoverse~\cite{chang2019argoverse, wilson2021argoverse} and the soft-mAP family on
WOMD~\cite{ettinger2021large}. Several efforts have introduced semantically
richer metrics: drivability- and classification-grounded
scores~\cite{phan2020covernet} and joint-overlap
measures~\cite{ngiam2022scene, shi2022motion}. Planning-coupled
benchmarks such as UniAD~\cite{hu2023planning} and VAD~\cite{jiang2023vad}
evaluate forecasters as components inside an end-to-end driving stack.
Our precedence coverage, order-collapse rate, and bad-winner selection
diagnostics fit within this broader move toward semantically grounded
evaluation, and specifically isolate the ordinal interaction axis that
displacement and overlap metrics do not separate.

\section{Method}
\label{sec:method}

\begin{figure*}
    \centering
    \includegraphics[width=1.0\linewidth]{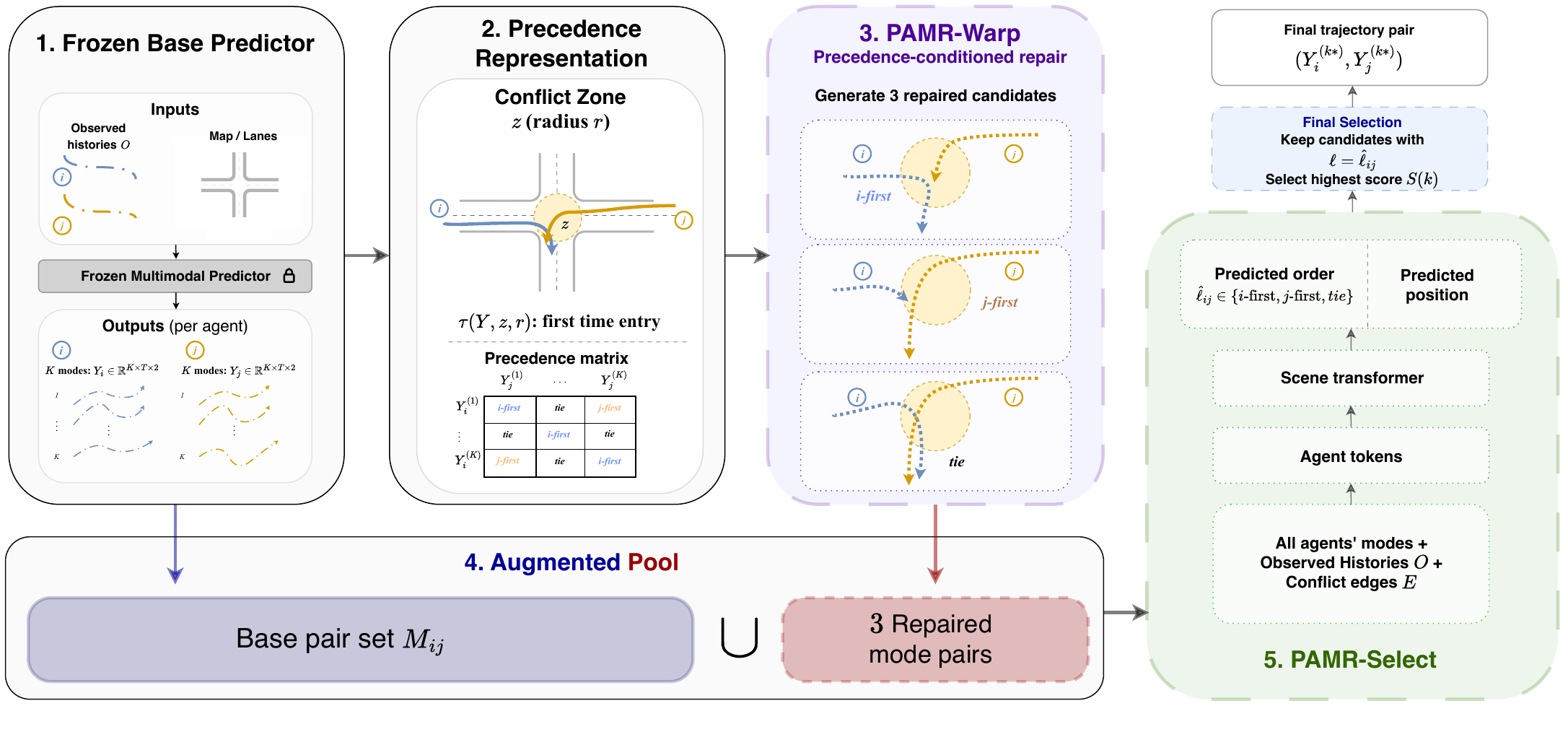}

\caption{\textbf{PAMR pipeline.}
A frozen multimodal predictor provides the base mode pairs.
PAMR-Warp augments them with precedence-targeted candidates for
$i$-first, $j$-first, and tie, and PAMR-Select predicts the interaction
order and selects a consistent candidate. The base predictor remains
frozen throughout.}
    \label{fig:PAMR}
\end{figure*}

\subsection{Problem Formulation}
\label{subsec:problem}

We consider the output of a frozen multimodal trajectory predictor. For each agent \(i\), the predictor produces \(K\) possible futures,
\[
    Y_i \in \mathbb{R}^{K \times T \times 2},
\]
where \(T\) is the prediction horizon and each point is a two-dimensional position. We denote the \(a\)-th future mode of agent \(i\) by \(Y_i^{(a)}\), and its mode logit by \(\pi_i^{(a)}\). The observed past trajectory is denoted by \(O_i\). This notation describes the per-agent output case. For a
conflict pair $(i,j)$, the valid base pair set is the Cartesian product
\[
\mathcal{M}_{ij}
=
\{(Y_i^{(a)},Y_j^{(b)}):a,b\in\{1,\ldots,K\}\},
\]
with $|\mathcal{M}_{ij}|=K^2$. For a predictor that instead emits $K$
joint scene-level hypotheses, the valid pair set is
\[
\mathcal{M}_{ij}
=
\{(Y_i^{(k)},Y_j^{(k)})\}_{k=1}^{K},
\]
with $|\mathcal{M}_{ij}|=K$, since different mode indices correspond to
different joint hypotheses.

Our method reasons about where agents move and, more importantly for interactive scenes, about the order in which they pass through shared conflict regions. We define such regions using map topology. Lane centerline endpoints are clustered within a fixed spatial radius, and clusters containing endpoints from multiple lanes are treated as intersection or merge zones. Each zone is represented by a center \(z \in \mathbb{R}^{2}\) and an entry radius \(r\). A vehicle pair \((i,j)\) is included when both ground-truth futures enter the same zone during the prediction horizon.~\cref{fig:PAMR} shows the PAMR architectural pipeline.

For a trajectory \(Y\), the first time it enters a zone is
\begin{equation}
    \tau(Y,z,r)
    =
    \min \{t : \|Y[t]-z\|_2 < r\}.
    \label{eq:first_entry}
\end{equation}
If the trajectory never enters the zone, $\tau$ is set to $+\infty$.
Precedence is defined only for predicted trajectory pairs for which both
entry times are finite; if either trajectory does not enter the zone, that
pair is treated as non-interacting and is not assigned a precedence label.
For interacting trajectory pairs,
\begin{equation}
\ell(Y_i,Y_j)=
\begin{cases}
i\text{-first}, & \tau_i < \tau_j-m,\\
j\text{-first}, & \tau_j < \tau_i-m,\\
\text{tie}, & \text{otherwise}.
\end{cases}
\label{eq:precedence}
\end{equation}
where \(\tau_i=\tau(Y_i,z,r)\), \(\tau_j=\tau(Y_j,z,r)\), and \(m\) is a temporal margin. The same rule is used for ground-truth trajectories to obtain
\(\ell_{ij}^{*}\) and for predicted mode pairs to obtain their realized
precedence labels. A predictor may be geometrically diverse while its modes
still imply nearly the same interaction order, motivating precedence-aware
repair.

\textbf{Ordinal diagnostics.}
For an evaluated candidate pool of size $K'$, let
$\{\ell^{(k)}\}_{k=1}^{K'}$ denote the precedence labels realized by its
candidate pairs. For selected candidate $k^\star$,
we define
\begin{equation}
\begin{aligned}
\mathrm{PC} &= \mathbf{1}\!\left[\ell_{ij}^{*}\in\{\ell^{(k)}\}\right],
&
\mathrm{OC} &= \mathbf{1}\!\left[\left|\{\ell^{(k)}\}\right|=1\right],
\\
\mathrm{BW} &= \mathbf{1}\!\left[\ell^{(k^\star)}\neq\ell_{ij}^{*}\right].
\end{aligned}
\label{eq:ordinal_metrics}
\end{equation}
Coverage measures whether the candidate set contains the ground-truth order, order collapse whether all candidates imply the same order, and bad-winner whether the selected candidate has the wrong order. OC measures ordinal diversity rather than standalone forecast quality and can in principle be reduced by implausible low-probability modes; it should therefore be interpreted jointly with PC, BW, and geometric quality. PAMR-Warp targets coverage and collapse, while PAMR-Select targets bad-winner errors.

\subsection{Precedence-Aware Mode Repair}
\label{subsec:pamr}

The central object in PAMR is an augmented candidate pool. For a conflict pair
$(i,j,z)$, we retain the valid base pair set $\mathcal{M}_{ij}$ and add three
repaired candidates, one for each possible precedence relation:
\begin{equation}
\mathcal{P}_{ij}
=
\mathcal{M}_{ij}
\cup
\{(\widehat{Y}_i^q,\widehat{Y}_j^q)\}_{q},
\label{eq:pool}
\end{equation}
where $q\in\{i\text{-first},j\text{-first},\text{tie}\}$.
This pool is constructed by PAMR-Warp and ranked by PAMR-Select. PAMR-Warp generates a plausible candidate for each interaction order, while PAMR-Select predicts which order should be selected in the scene.

At inference, PAMR-Select predicts an order \(\widehat{\ell}_{ij}\) for the
pair. Among candidates whose realized precedence matches this prediction, we
select
\begin{equation}
k^{*}
=
\arg\max_{k:\,\ell(\mathcal{P}_{ij}^{(k)})=\widehat{\ell}_{ij}} S(k).
\label{eq:selection}
\end{equation}
Here $S(k)$ is a confidence score derived from the base predictor. Base mode
pairs use the product of their base probabilities, while repaired candidates
inherit the confidence of the source mode pair from which they were generated.
If no candidate matches $\widehat{\ell}_{ij}$, we select the highest-scoring
candidate in the full pool.

\subsection{PAMR-Warp}
\label{subsec:warp}

PAMR-Warp generates the repaired candidates in Eq.~\eqref{eq:pool}. For each target order $q$, in the per-agent-output case we
choose a source from the $K^2$ cross-agent mode pairs. Let
$p_i=\operatorname{softmax}(\pi_i)$ and
$p_j=\operatorname{softmax}(\pi_j)$; we score a source pair
$(Y_i^{(a)},Y_j^{(b)})$ by
$S_{\mathrm{src}}(a,b)=p_i^{(a)}p_j^{(b)}$.
We prioritize high-confidence pairs that already realize $q$. If none exist,
we prioritize pairs where both agents enter the zone, and otherwise use an
arbitrary pair. For joint scene-level outputs, a joint-preserving variant
instead restricts this source set to the $K$ co-indexed hypotheses.

Given a source pair \((Y_i^{(a_q)},Y_j^{(b_q)})\), histories \((O_i,O_j)\), zone \(z\), and requested order \(q\), PAMR-Warp outputs
\[
    (\widehat{Y}_i^{q},\widehat{Y}_j^{q}).
\]
The variable \(q\) is a control input, not a ground-truth label. It specifies which counterfactual order the module should realize.

The repair should change the interaction order without discarding the base predictor's trajectory geometry. For this reason, PAMR-Warp does not generate a new path from scratch. Instead, it modifies each source trajectory through two controlled operations:
\begin{equation}
    \widehat{Y}
    =
    \operatorname{Warp}(Y;\phi)+\delta .
    \label{eq:warp_form}
\end{equation}
Here \(Y\in\mathbb{R}^{T\times 2}\) is the source trajectory, \(\widehat{Y}\in\mathbb{R}^{T\times 2}\) is the repaired trajectory, \(\phi\) is a time-warping function, and \(\delta\in\mathbb{R}^{T\times 2}\) is a small spatial residual. The role of \(\phi\) is to change the rate at which the agent progresses along the original trajectory. For example, if \(\phi(t)>t\), the repaired trajectory at time \(t\) samples a later point from the source trajectory, making the agent appear further along the path. Conversely, if \(\phi(t)<t\), the agent progresses more slowly. The residual \(\delta\) is added only to allow small geometric corrections after retiming.

The warp \(\phi\) maps each output timestep \(t\in\{0,\ldots,T-1\}\) to a continuous source time \(\phi(t)\in[0,T-1]\). The warped position is obtained by linear interpolation between the two neighboring source positions around \(\phi(t)\). Thus, the temporal warp changes when trajectory points are reached, while largely preserving the spatial path.

We parameterize $\phi$ to be monotonic by construction. Here, $K_w$
denotes the number of learned warp segments, with one control logit $c_k$
per segment. Their positive normalized cumulative sums define the warp
anchors:
\begin{equation}
\phi_k
=
(T-1)
\frac{\sum_{u=1}^{k}
[\operatorname{softplus}(c_u)+\epsilon]}
{\sum_{u=1}^{K_w}
[\operatorname{softplus}(c_u)+\epsilon]} .
\label{eq:warp_anchors}
\end{equation}
Together with the initial anchor \(0\), linear interpolation between consecutive
anchors defines \(\phi(t)\). Positivity preserves their ordering, making the
warp monotonic, while the construction fixes the endpoints at \(0\) and \(T-1\).

To train PAMR-Warp, we use a differentiable approximation to
Eq.~\eqref{eq:first_entry}. The hard inside-zone test is replaced by
\[
\sigma\!\left(
\frac{r-\|Y[t]-z\|_2}{\sigma_s}
\right),
\]
whose cumulative soft occupancy yields the differentiable entry time
\(\tau_{\mathrm{soft}}(Y,z,r)\). For a repaired pair, let
\[
\Delta
=
\tau_{\mathrm{soft}}(\widehat{Y}_i^{q},z,r)
-
\tau_{\mathrm{soft}}(\widehat{Y}_j^{q},z,r).
\]
The precedence loss is
\begin{equation}
\mathcal{L}_{\mathrm{prec}}
=
\begin{cases}
[\Delta+m]_+, & q=i\text{-first},\\
[-\Delta+m]_+, & q=j\text{-first},\\
[|\Delta|-m]_+, & q=\text{tie}.
\end{cases}
\label{eq:prec_loss}
\end{equation}
This loss directly enforces the order requested by \(q\).

The geometric reconstruction term is applied only when the requested order matches the observed ground-truth order:
\begin{equation}
\begin{split}
\mathcal{L}_{\mathrm{rec}}
=
\mathbf{1}[q=\ell_{ij}^{*}]
\big(
&\|\widehat{Y}_i^{q}-Y_i^{*}\|_F^2\\
+&\|\widehat{Y}_j^{q}-Y_j^{*}\|_F^2
\big).
\end{split}
\label{eq:rec_loss}
\end{equation}
This prevents counterfactual candidates from being pulled toward a ground-truth trajectory with a different order. The full objective is
\begin{equation}
\begin{split}
\mathcal{L}_{\mathrm{Warp}}
=
&\lambda_p\mathcal{L}_{\mathrm{prec}}
+\lambda_r\mathcal{L}_{\mathrm{rec}}\\
&+\lambda_{\delta}\|\delta\|_2^2
+\lambda_{\phi}\|\phi-\mathrm{id}\|_2^2
+\lambda_s\|\nabla_t^2\delta\|_2^2 .
\end{split}
\label{eq:warp_loss}
\end{equation}
The regularizers make the repair conservative: the residual remains small, the warp remains close to identity unless needed, and spatial corrections are smooth.

\subsection{PAMR-Select}
\label{subsec:select}

PAMR-Warp creates a pool with explicit precedence alternatives. PAMR-Select predicts which alternative should be preferred. Unlike PAMR-Warp, which acts on one conflict pair at a time, PAMR-Select operates on the full scene graph.

For a scene with $N$ agents, the inputs are predicted
modes $Y\in\mathbb{R}^{N\times K\times T\times 2}$, logits
$\pi\in\mathbb{R}^{N\times K}$, observed histories
$O\in\mathbb{R}^{N\times T_o\times 2}$, and conflict edges $\mathcal{E}=\{(a,b,z_{ab}) : a,b\in\{1,\ldots,N\},\ (a,b)
\text{ is a conflict pair}\}$. Each agent is encoded as a node. We first embed all \(K\) modes and average them using the base mode probabilities:
\begin{equation}
    e_n
    =
    \sum_{k=1}^{K}
    \operatorname{softmax}(\pi_n)_k
    f_{\mathrm{mode}}(Y_n^{(k)}).
    \label{eq:mode_embedding}
\end{equation}
This mode summary is concatenated with an encoding of the observed history. A transformer encoder is then applied over all agent tokens to obtain contextualized node features \(h_1,\ldots,h_N\).

For each conflict edge \((a,b,z_{ab})\), the order head predicts logits over
\(\{a\text{-first},b\text{-first},\text{tie}\}\):
\begin{equation}
s_{ab}
=
f_{\mathrm{ord}}
\!\left(
[h_a,h_b,h_a-h_b,h_a\odot h_b,f_z(z_{ab})]
\right)
\in\mathbb{R}^{3}.
\label{eq:order_logits}
\end{equation}
The logits are supervised with cross-entropy against \(\ell_{ab}^{*}\),
defining \(\mathcal{L}_{\mathrm{ord}}\).

Pairwise order decisions may be individually plausible but globally inconsistent. For example, predicting \(A\prec B\), \(B\prec C\), and \(C\prec A\) creates a cycle. To discourage such contradictions, we form a scene-level soft precedence
adjacency matrix $A\in\mathbb{R}_{\geq 0}^{N\times N}$ by aggregating the
edge-wise order predictions, where $A_{ab}$ represents the predicted
precedence score from agent $a$ to agent $b$, and apply the NoTears
acyclicity penalty~\cite{zheng2018dagstearscontinuousoptimization}:
\begin{equation}
    \mathcal{L}_{\mathrm{acyc}}
    =
    \operatorname{tr}\left(\exp(A\odot A)\right)-N.
    \label{eq:acyc}
\end{equation}
At inference, if the edge-wise predictions contain a cycle, we rank agents by their net before-after probabilities and reorient ordered edges according to this ranking while preserving ties.

PAMR-Select also uses an auxiliary role-conditioned position head during training. For each role \(\rho\in\{\text{first},\text{second},\text{tie}\}\), the head predicts soft weights \(w_{n,\rho}\) over the frozen modes and forms
\(\widehat{Y}_n^\rho=\sum_k w_{n,\rho,k}Y_n^{(k)}\).
The auxiliary head is not used for final trajectory output. The Select objective is
\begin{equation}
\begin{split}
\mathcal{L}_{\mathrm{Select}}
=
&\mathcal{L}_{\mathrm{ord}}
+\lambda_a\mathcal{L}_{\mathrm{acyc}}\\
&+\lambda_{\mathrm{pos}}\mathcal{L}_{\mathrm{pos}}
+\lambda_{\mathrm{div}}\mathcal{L}_{\mathrm{div}} .
\end{split}
\label{eq:select_loss}
\end{equation}
Here, \(\mathcal{L}_{\mathrm{pos}}\) is the mean displacement between the trajectory associated with the ground-truth role and the ground-truth future, while
\(\mathcal{L}_{\mathrm{div}}=\frac{1}{N}\sum_n[d_{\mathrm{div}}-\frac{1}{T}\sum_t
\|\widehat{Y}_n^{\mathrm{first}}[t]-\widehat{Y}_n^{\mathrm{second}}[t]\|_2]_+\) where $d_{\mathrm{div}}$ is a scalar diversity margin. This term
discourages trajectories from collapsing.

\section{Experiments}
\label{sec:exp}

\paragraph{Datasets and base predictors.}
\textbf{Argoverse 1 at $K{=}6$} with HiVT~\cite{zhou2022hivt} and HPNet~\cite{Tang_2024_CVPR};
\textbf{Argoverse 2 at $K{=}6$} with QCNet~\cite{Zhou_2023_CVPR}, SIMPL~\cite{zhang2024simpl}, and DONUT \cite{knoche2025donut};
\textbf{nuScenes at $K{=}10$} with LAFormer~\cite{laformer}, MTP~\cite{cui2019multimodal}, and AgentFormer~\cite{yuan2021agentformer};
\textbf{WOMD at $K{=}6$} with HPTR~\cite{NEURIPS2023_b37c2e26}, AutoBot~\cite{giris2022latent}, and Wayformer~\cite{wayformer}.

\textbf{Conflict-pair extraction.}
We construct the evaluation set using the HD map and ground-truth
trajectories, so the same conflict pairs are used for every predictor.
For each scene, we first identify map-defined conflict zones from the
lane graph by clustering nearby centerline points from intersection or
junction lanes and retaining clusters supported by multiple lane
segments. Each retained cluster defines a zone center \(z\), corresponding
to a location where lane paths meet, merge, or cross. We then use
ground-truth futures to determine which agents actually interact at each
zone. An agent is assigned an entry time when its future trajectory first
enters a disc of radius \(r=2.5\,\mathrm{m}\) around \(z\) (close to the median vehicle half-length
computed from dataset annotations), provided it
approaches the zone during the prediction horizon and was not already
inside it during the observed history. A conflict pair is formed when two
agents enter the same zone, and its ground-truth precedence label is
determined from their entry times: one agent is first if it enters at
least \(0.5\,\mathrm{s}\) earlier, and otherwise the pair is treated as
simultaneous. To avoid counting trivial same-lane following as an interaction, we apply a filter combining spatial, lane, and heading criteria. Different-lane approaches and crossing/encounter angles help distinguish interaction-bearing conflicts from ordinary leader--follower motion. 

\textbf{Training and evaluation.} The base predictor is held frozen.
PAMR is trained per base predictor on
conflict pairs only. Ordinal evaluation is performed on the standard validation split's conflict pairs. The ground-truth precedence label is obtained by
applying~\cref{sec:method} to the dataset's ground-truth trajectories, with the simultaneity tolerance
$m = 0.5$\,s set uniformly across datasets.

\textbf{Metrics.} We report precedence coverage (PC$\uparrow$),
order-collapse rate (OC$\downarrow$), and bad-winner selection
(BW$\downarrow$) as defined in \cref{sec:method}.
We additionally report conventional minADE on the full benchmark split, computed over the complete candidate pool of each setting. In contrast, minADE$_c$ is evaluated only on conflict cases and minimizes ADE over candidates realizing the ground-truth precedence; the two metrics are therefore not directly comparable.
We also report the selected top-1 precedence accuracy
Acc$_1 = 1-\mathrm{BW}$. Following standard practice
~\cite{wilson2021argoverse}, minADE on
datasets with ground-truth future trajectories follows the minimum-of-$K$
convention. BW and Acc1 are computed from the candidate selected under each setting.

\begin{figure}[t]
  \centering
  \includegraphics[width=0.45\textwidth]{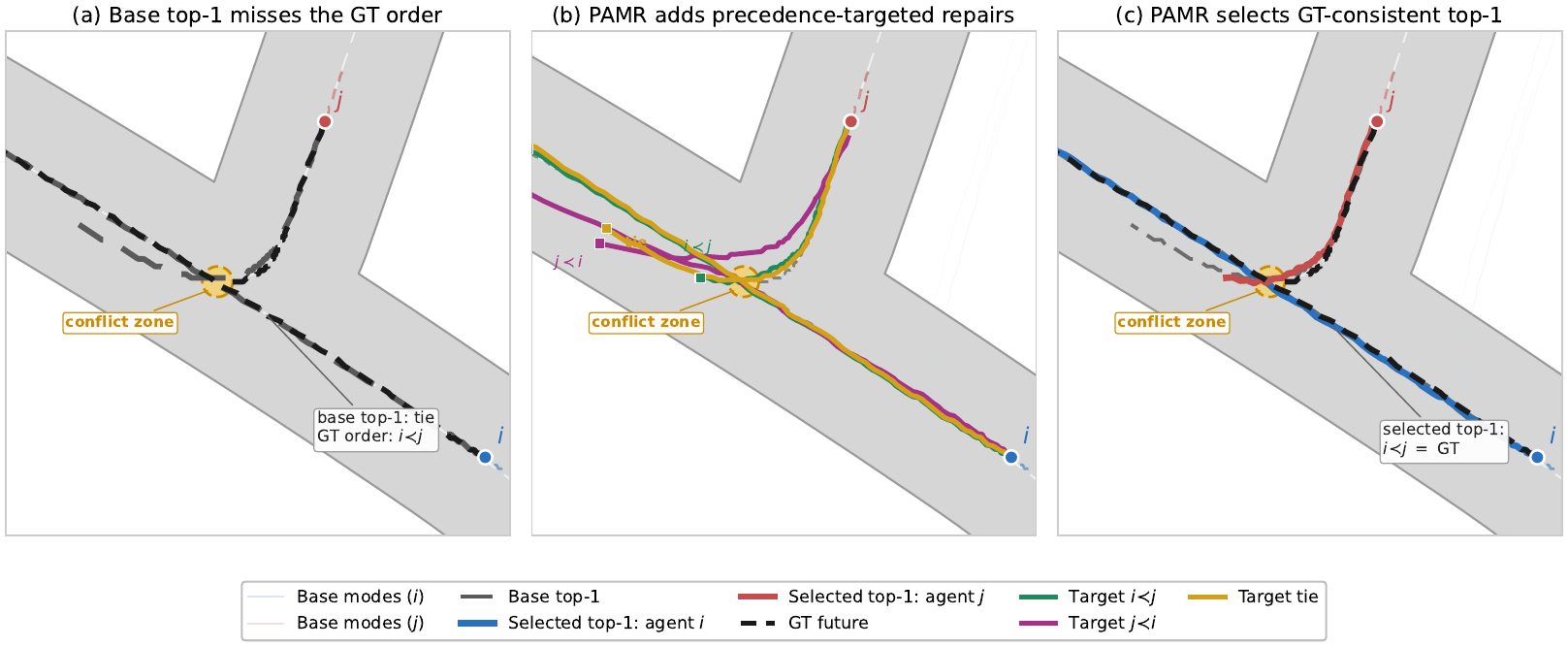}
  \caption{\textbf{Qualitative PAMR repair on a WOMD/HPTR conflict pair.}
The base top-1 predicts a tie while the ground truth is $i \prec j$.
PAMR-Warp adds precedence-targeted candidates, and PAMR-Select chooses
the ground-truth-consistent $i \prec j$ mode.}
  \label{fig:qualitative}
\end{figure}

\textbf{Results.}
\Cref{tab:main} shows a consistent pattern across datasets and predictors:
base forecasts exhibit substantial ordinal failure despite reasonable geometric
accuracy, while PAMR improves precedence accuracy and reduces bad-winner
selection in every evaluated setting. Order collapse also decreases with the
full model, showing that the gain is not merely due to re-ranking but also to
greater ordinal diversity in the candidate pool. The ablations separate these
effects: Warp-only substantially reduces collapse but cannot recover cases
where the base pool misses the ground-truth conflict itself, since re-timing
cannot introduce an interaction absent from the predicted trajectories.
Select-only improves the selected winner without changing the candidate pool,
while the full model combines both benefits.
Because PAMR retains all base modes, $\mathrm{minADE}$ cannot worsen by
construction and can only improve or remain unchanged; it improves slightly
in every evaluated setting. The modest gains are expected since PAMR
modifies only conflict cases. Crucially,
$\mathrm{minADE}_c$ improves on 3/4 datasets, showing that the repaired
correct-precedence candidates are not merely ordinally diverse but can also be
geometrically more accurate. The increase on WOMD comes from newly covered,
harder conflicts that have no correct-precedence candidate in the base pool.
\Cref{fig:qualitative} shows a representative repair that changes
the selected precedence while preserving a plausible trajectory.  Additional experiments in the supplement show that PAMR also generalizes
to unseen predictors and datasets without adaptation. Further
implementation details, analyses are provided
in the supplement.

\begin{table*}[t]
\centering
\scriptsize
\setlength{\tabcolsep}{5.0pt}
\renewcommand{\arraystretch}{0.84}
\caption{\textbf{Precedence repair on interaction conflicts.}
PC, OC, BW, minADE, minADE$_c$, and top-mode precedence accuracy
(Acc$_1$) are reported.}
\label{tab:main}
\resizebox{0.96\textwidth}{!}{%
\begin{tabular}{ll l rrr c r r}
\toprule
Data & Predictor & Setting & PC & OC & BW & minADE & minADE$_c$ & Acc$_1$ \\
\midrule

\multirow{8}{*}{AV1}
 & \multirow{4}{*}{HiVT \cite{zhou2022hivt}}
   & Base        & 84.4 & 90.8 & 27.3 & 0.660 & 1.072 & 72.7 \\
 & & Warp-only   & \textbf{86.2} & \textbf{45.2} & 27.3 & \textbf{0.659} & \textbf{1.027} & 72.7 \\
 & & Select-only & 84.4 & 90.8 & \textbf{23.5} & 0.660 & 1.072 & \textbf{76.5} \\
 & & Full        & \textbf{86.2} & \textbf{45.2} & \textbf{23.5} & \textbf{0.659} & \textbf{1.027} & \textbf{76.5} \\
\cmidrule(l){2-9}
 & \multirow{4}{*}{HPNet \cite{Tang_2024_CVPR}}
   & Base        & 89.6 & 93.9 & 24.9 & 0.640 & 0.980 & 75.1 \\
 & & Warp-only   & \textbf{91.4} & \textbf{42.1} & 24.9 & \textbf{0.639} & \textbf{0.949} & 75.1 \\
 & & Select-only & 89.6 & 93.9 & \textbf{17.6} & 0.640 & 0.980 & \textbf{82.4} \\
 & & Full        & \textbf{91.4} & \textbf{42.1} & \textbf{17.6} & \textbf{0.639} & \textbf{0.949} & \textbf{82.4} \\

\midrule

\multirow{12}{*}{AV2}
 & \multirow{4}{*}{QCNet \cite{Zhou_2023_CVPR}}
   & Base        & 62.5 & 95.7 & 51.8 & 0.640 & 1.451 & 48.2 \\
 & & Warp-only   & \textbf{64.3} & \textbf{4.2} & 51.8 & \textbf{0.636} & \textbf{1.387} & 48.2 \\
 & & Select-only & 62.5 & 95.7 & 41.9 & 0.640 & 1.451 & 58.1 \\
 & & Full        & \textbf{64.3} & \textbf{4.2} & \textbf{41.2} & \textbf{0.636} & \textbf{1.387} & \textbf{58.8} \\
\cmidrule(l){2-9}
 & \multirow{4}{*}{SIMPL \cite{zhang2024simpl}}
   & Base        & 27.2 & 93.7 & 82.2 & 0.660 & 1.881 & 17.8 \\
 & & Warp-only   & \textbf{27.8} & \textbf{8.7} & 82.2 & \textbf{0.657} & \textbf{1.786} & 17.8 \\
 & & Select-only & 27.2 & 93.7 & 75.5 & 0.660 & 1.881 & 24.5 \\
 & & Full        & \textbf{27.8} & \textbf{8.7} & \textbf{75.2} & \textbf{0.657} & \textbf{1.786} & \textbf{24.8} \\
\cmidrule(l){2-9}
 & \multirow{4}{*}{DONUT \cite{knoche2025donut}}
   & Base        & 84.3 & 95.1 & 33.6 & 0.630 & 1.165 & 66.4 \\
 & & Warp-only   & \textbf{85.2} & \textbf{30.3} & 33.6 & \textbf{0.626} & \textbf{1.150} & 66.4 \\
 & & Select-only & 84.3 & 95.1 & 21.2 & 0.630 & 1.165 & 78.8 \\
 & & Full        & \textbf{85.2} & \textbf{30.3} & \textbf{20.8} & \textbf{0.626} & \textbf{1.150} & \textbf{79.2} \\

\midrule

\multirow{12}{*}{nuSc}
 & \multirow{4}{*}{LAformer \cite{laformer}}
   & Base        & 87.1 & 96.7 & 51.4 & 0.930 & 1.547 & 48.6 \\
 & & Warp-only   & \textbf{91.4} & \textbf{59.4} & 51.4 & \textbf{0.926} & \textbf{1.542} & 48.6 \\
 & & Select-only & 87.1 & 96.7 & 14.3 & 0.930 & 1.547 & 85.7 \\
 & & Full        & \textbf{91.4} & \textbf{59.4} & \textbf{10.0} & \textbf{0.926} & \textbf{1.542} & \textbf{90.0} \\
\cmidrule(l){2-9}
 & \multirow{4}{*}{MTP \cite{cui2019multimodal}}
   & Base        & 61.4 & 95.4 & 80.0 & 2.930 & 2.422 & 20.0 \\
 & & Warp-only   & \textbf{65.7} & \textbf{63.0} & 80.0 & \textbf{2.914} & \textbf{2.354} & 20.0 \\
 & & Select-only & 61.4 & 95.4 & 42.9 & 2.930 & 2.422 & 57.1 \\
 & & Full        & \textbf{65.7} & \textbf{63.0} & \textbf{38.6} & \textbf{2.914} & \textbf{2.354} & \textbf{61.4} \\
\cmidrule(l){2-9}
 & \multirow{4}{*}{AgentFormer \cite{yuan2021agentformer}}
   & Base        & 74.3 & 100.0 & 78.6 & 1.450 & 2.882 & 21.4 \\
 & & Warp-only   & \textbf{80.0} & \textbf{66.7} & 78.6 & \textbf{1.413} & \textbf{2.502} & 21.4 \\
 & & Select-only & 74.3 & 100.0 & 28.6 & 1.450 & 2.882 & 71.4 \\
 & & Full        & \textbf{80.0} & \textbf{66.7} & \textbf{24.3} & \textbf{1.413} & \textbf{2.502} & \textbf{75.7} \\

\midrule

\multirow{12}{*}{WOMD}
 & \multirow{4}{*}{HPTR \cite{NEURIPS2023_b37c2e26}}
   & Base        & 67.2 & 97.7 & 43.3 & 0.730 & \textbf{2.117} & 56.7 \\
 & & Warp-only   & \textbf{76.4} & \textbf{35.3} & 43.3 & \textbf{0.699} & 2.158 & 56.7 \\
 & & Select-only & 67.2 & 97.7 & 36.5 & 0.730 & \textbf{2.117} & 63.5 \\
 & & Full        & \textbf{76.4} & \textbf{35.3} & \textbf{28.5} & \textbf{0.699} & 2.158 & \textbf{71.5} \\
\cmidrule(l){2-9}
 & \multirow{4}{*}{AutoBot \cite{giris2022latent}}
   & Base        & 42.3 & 98.8 & 71.0 & 0.600 & \textbf{1.793} & 29.0 \\
 & & Warp-only   & \textbf{57.8} & \textbf{58.2} & 70.4 & \textbf{0.580} & 2.351 & 29.6 \\
 & & Select-only & 42.3 & 98.8 & 59.2 & 0.600 & \textbf{1.793} & 40.8 \\
 & & Full        & \textbf{57.8} & \textbf{58.2} & \textbf{44.6} & \textbf{0.580} & 2.351 & \textbf{55.4} \\
\cmidrule(l){2-9}
 & \multirow{4}{*}{Wayformer \cite{wayformer}}
   & Base        & 45.6 & 98.7 & 68.6 & 0.430 & \textbf{1.656} & 31.4 \\
 & & Warp-only   & \textbf{59.4} & \textbf{55.1} & 68.7 & \textbf{0.422} & 2.205 & 31.3 \\
 & & Select-only & 45.6 & 98.7 & 55.9 & 0.430 & \textbf{1.656} & 44.1 \\
 & & Full        & \textbf{59.4} & \textbf{55.1} & \textbf{43.0} & \textbf{0.422} & 2.205 & \textbf{57.0} \\

\bottomrule
\end{tabular}%
}
\end{table*}

\section{Conclusion and Future Work}
\label{sec:conclusion}

This paper studied ordinal uncertainty in interactive trajectory forecasting by
formalizing agent--zone precedence and introducing diagnostics for precedence
coverage, order collapse, and bad-winner selection. We showed that $K$-mode
predictors can remain ordinally deficient despite geometric diversity. PAMR
addresses this with a lightweight post-hoc pipeline that augments frozen
predictors with precedence-targeted candidates and selects an order-consistent
output. Across datasets and forecasting architectures, PAMR reduces order
collapse and bad-winner selection while preserving geometric accuracy. Future
work will integrate precedence awareness directly into forecasting objectives and
extend it beyond map-derived conflict zones.
\FloatBarrier
{
    \small
    \bibliographystyle{ieeenat_fullname}
    \bibliography{main}
}

\clearpage
\maketitlesupplementary
\setcounter{section}{0}
\setcounter{subsection}{0}
\setcounter{table}{0}
\setcounter{figure}{0}
\setcounter{equation}{0}
\renewcommand{\thesection}{S\arabic{section}}
\renewcommand{\thetable}{S\arabic{table}}
\renewcommand{\thefigure}{S\arabic{figure}}
\renewcommand{\theequation}{S\arabic{equation}}
\renewcommand{\theHsection}{supp.\arabic{section}}
\renewcommand{\theHtable}{supp.\arabic{table}}
\renewcommand{\theHfigure}{supp.\arabic{figure}}
\renewcommand{\theHequation}{supp.\arabic{equation}}

\section{Implementation Details}
\label{sec:supp:impl}

Table~\ref{tab:S-config} shows per-dataset configuration.

\paragraph{Conflict-zone extraction.}
Zone centers are derived from the HD map only. We cluster centerline waypoints
of intersection and junction lanes with a greedy spatial pass (merge
radius $3$\,m) and keep clusters supported by at least two lanes; each
cluster centroid is a zone center $z$. Given these map-derived zones, a
vehicle is admitted to a zone when its ground-truth future approaches within
$4$\,m and was not already inside the entry disc of radius $r{=}2.5$\,m
during the observed history; its entry time is the first step within $r$ of
$z$. A pair is a conflict candidate when both ground-truth futures enter the
same zone, labelled with the simultaneity margin
$\tau_{\text{sim}}{=}0.5$\,s. We keep pairs that come
within $5$\,m at a common time, differ in future heading angle by more than
$45^{\circ}$, or occupy separate lanes at the last observation. Predictions are not used in zone
construction, candidate extraction, or precedence labelling. 

\begin{table}[!ht]
\centering\small
\setlength{\tabcolsep}{4pt}
\begin{tabular}{l c c c c}
\toprule
Dataset & Obs. & Pred. & Rate & $K$ \\
\midrule
Argoverse 1 & 20 & 30 & 10\,Hz & 6 \\
Argoverse 2 & 50 & 60 & 10\,Hz & 6 \\
nuScenes    & 4  & 12 & 2\,Hz  & 10 \\
WOMD        & 11 & 80 / 59 & 10\,Hz & 6 \\
\bottomrule
\end{tabular}
\caption{Per-dataset configuration. WOMD horizons are $80$ steps (HPTR)
and $59$ steps (AutoBot, Wayformer).}
\label{tab:S-config}
\end{table}

\paragraph{PAMR-Warp.}
A 1D-convolutional encoder (hidden dimension 32) embeds
the source mode pair and histories and predicts, per agent, $K_w{=}8$
control logits for the warp segments (yielding $K_w+1=9$ anchors) and a
$K_\delta{=}6$-point spatial residual. The soft-zone temperature is
$\sigma_s{=}0.5$.

\paragraph{PAMR-Select.}
A transformer encoder (embedding dimension $d{=}128$, $3$ layers, $4$
heads, feed-forward dimension $4d$) operates over agent tokens, each the
probability-weighted mode embedding concatenated with a history encoding.
The transformer predicts pairwise precedence from the \(K\) frozen base modes and observed histories; the predicted order is then used to select a consistent candidate from the augmented pair pool.

\paragraph{Training.}
PAMR-Warp is trained with Adam (learning rate $10^{-3}$) and PAMR-Select
with AdamW (learning rate $3{\times}10^{-4}$), each per base predictor on
the training-split conflict pairs with the base predictor frozen, at batch
size $64$ for $40$ epochs on a single NVIDIA RTX PRO~6000 GPU.

\section{Computational Cost}
\label{sec:supp:cost}

PAMR-Warp has ${\approx}50$k trainable parameters and PAMR-Select
${\approx}783$k, leaving the base predictor frozen. Per-pair inference
averages $0.5$\,ms for PAMR-Select and $1.6$\,ms for the three Warp
candidates. As PAMR runs only on the sparse conflict pairs, this overhead
is small relative to base-predictor latency ($10$--$100$\,ms/scene).

\section{PAMR-Select Is Not Simply a Learned Re-Ranker}
\label{sec:supp:rerank}

PAMR-Select is a learned module, so a natural question is whether its
gains could be obtained by any learned re-ranker over the base mode pairs. We
train a re-ranker with the same backbone, capacity, and inputs as
PAMR-Select, on the same conflict pairs, but with a direct candidate
scoring head in place of the order-prediction and order-consistency
mechanism, and without warp candidates. \Cref{tab:S-rerank} reports the
result on both the base and PAMR-Warp augmented pools.

PAMR-Select outperforms the re-ranker on every predictor, both on the
base pool (vs.\ Select-only) and on the augmented pool (vs.\ full PAMR).
The re-ranker does not consistently benefit from the augmented pool, and on several
predictors is harmed by it, because without an explicit order
representation it cannot tell which added candidate realizes the intended
precedence. The improvement therefore comes from the precedence
formulation, not from learned re-ranking or added capacity. The re-ranker
is a genuine baseline rather than a degenerate one: on the larger WOMD
sets it approaches Select-only and exceeds the base, yet still trails full
PAMR.

\begin{table}[t]
\centering\small
\setlength{\tabcolsep}{3pt}
\caption{Bad-winner rate (BW) of a
same-capacity learned re-ranker vs.\ PAMR.}
\label{tab:S-rerank}
\begin{tabular}{l r r r r r}
\toprule
& \multicolumn{1}{c}{Base}
& \multicolumn{2}{c}{Base pair pool}
& \multicolumn{2}{c}{Augmented pool} \\
\cmidrule(lr){3-4}\cmidrule(lr){5-6}
Predictor & & Re-rank & PAMR-Select & Re-rank & \textbf{PAMR} \\
\midrule
HiVT        & 27.3 & 32.9 & 23.5 & 32.9 & \textbf{23.5} \\
HPNet       & 24.9 & 30.5 & 17.6 & 26.0 & \textbf{17.6} \\
QCNet       & 51.8 & 47.7 & 41.9 & 48.6 & \textbf{41.2} \\
SIMPL       & 82.2 & 78.0 & 75.5 & 78.9 & \textbf{75.2} \\
LAformer    & 51.4 & 54.3 & 14.3 & 54.3 & \textbf{10.0} \\
MTP         & 80.0 & 70.0 & 42.9 & 70.0 & \textbf{38.6} \\
AgentFormer & 78.6 & 70.0 & 28.6 & 85.7 & \textbf{24.3} \\
HPTR        & 43.3 & 39.0 & 36.5 & 39.6 & \textbf{28.5} \\
AutoBot     & 71.0 & 61.6 & 59.2 & 61.7 & \textbf{44.6} \\
Wayformer   & 68.6 & 59.7 & 55.9 & 61.6 & \textbf{43.0} \\
\bottomrule
\end{tabular}
\end{table}

\section{The Gain Is Not From Extra Trajectories}
\label{sec:supp:matched}

PAMR augments the base pool with three candidates, so we verify the
improvement does not come from simply emitting more trajectories, using
two matched-pool controls.

\paragraph{Matched output count.}
Replacing the three lowest-confidence base mode pairs with the three Warp
candidates---keeping the output count at $|\mathcal{M}_{ij}|$ rather than $|\mathcal{M}_{ij}|{+}3$---matches
full PAMR. The gain is not
from a larger output set.

\paragraph{Matched pool size.}
We instead augment the base pool to $|\mathcal{M}_{ij}|{+}3$ with Gaussian-perturbed
copies of the top base modes ($\sigma{=}0.5$\,m). \cref{tab:S-matched}
contrasts this with the Warp pool. Random candidates raise coverage but
leave order collapse essentially unchanged: they scatter into spurious
labels without realizing a coherent alternative order, and bad-winner
stays at base level under a fixed selection rule. Only the
precedence-targeted Warp candidates lower order collapse, and only the
learned selector turns this into a reduction in bad-winner.

\begin{table}[t]
\centering\small
\setlength{\tabcolsep}{3pt}
\caption{Matched pool size ($|\mathcal{M}_{ij}|{+}3$): Gaussian-noise augmentation vs.\
PAMR.}
\label{tab:S-matched}
\begin{tabular}{l l c c c}
\toprule
Predictor & Pool & PC & OC & BW \\
\midrule
\multirow{2}{*}{QCNet}
 & base $+$ noise        & 72.6 & 92.9 & 51.5 \\
 & Warp $+$ Select       & 64.3 & \textbf{4.2}  & \textbf{41.2} \\
\addlinespace[1pt]
\multirow{2}{*}{HPNet}
 & base $+$ noise        & 92.7 & 89.7 & 24.9 \\
 & Warp $+$ Select       & 91.4 & \textbf{42.1} & \textbf{17.6} \\
\addlinespace[1pt]
\multirow{2}{*}{LAformer}
 & base $+$ noise        & 90.0 & 96.8 & 51.4 \\
 & Warp $+$ Select       & 91.4 & \textbf{59.4} & \textbf{10.0} \\
\addlinespace[1pt]
\multirow{2}{*}{HPTR}
 & base $+$ noise        & 76.0 & 92.4 & 44.0 \\
 & Warp $+$ Select       & 76.4 & \textbf{35.3} & \textbf{28.5} \\
\bottomrule
\end{tabular}
\end{table}

\section{Hyperparameter Sensitivity}
\label{sec:supp:sens}

\paragraph{Simultaneity tolerance.}
The entry radius $r$ determines the spatial threshold used to obtain each
trajectory's zone-entry time, while the simultaneity margin $m$
is applied to the resulting entry times
to distinguish ordered from simultaneous entry. Varying
$m$ by ${\pm}50\%$ around its $0.5$\,s default changes
bad-winner by at most ${\sim}2$\,pp (\cref{tab:S-tau}), with the default
at or near the optimum; PAMR's conclusions do not depend on this threshold.

\begin{table}[t]
\centering\small
\setlength{\tabcolsep}{6pt}
\caption{Bad-winner (BW${=}100{-}$Acc$_1$, \%; lower is better) vs.\ the
simultaneity margin $m$ (default $0.5$\,s). nuScenes
($2$\,Hz) is flat across its $0$--$1.0$\,s grid. The default is at or near
the optimum throughout.}
\label{tab:S-tau}
\begin{tabular}{l c c c}
\toprule
Predictor & $0.3$\,s & $0.5$\,s & $0.8$\,s \\
\midrule
QCNet    & 41.3 & \textbf{41.2} & 41.3 \\
HPNet    & 19.0 & \textbf{17.6} & 18.3 \\
LAformer & 10.0 & \textbf{10.0} & 10.0 \\
HPTR     & 28.6 & \textbf{28.5} & 29.3 \\
\bottomrule
\end{tabular}
\end{table}

\paragraph{Warp endpoint.}
The monotonic warp pins $\phi(T-1){=}T-1$. Replacing this with a per-sample
learnable endpoint scale leaves bad-winner and minADE$_c$ essentially
unchanged, and the learned scale $\bar{s}$ stays close to the pinned value
(\cref{tab:S-endpoint}); the constraint is not restrictive.

\begin{table}[!t]
\centering\small
\setlength{\tabcolsep}{6pt}
\caption{Pinned warp endpoint $\phi(T-1){=}T-1$ vs.\ a learnable per-sample
endpoint scale: bad-winner (BW) and the mean learned
scale $\bar{s}$. Results are unchanged and $\bar{s}{\approx}1$.}
\label{tab:S-endpoint}
\begin{tabular}{l c c c}
\toprule
Predictor & Pinned & Free & $\bar{s}$ \\
\midrule
QCNet    & 41.2 & 41.1 & 0.98 \\
HPNet    & 17.6 & 17.3 & 0.97 \\
LAformer & 10.0 & 10.0 & 0.98 \\
HPTR     & 28.5 & 27.9 & 0.96 \\
\bottomrule
\end{tabular}
\end{table}

\section{Robustness to the Conflict Radius}
\label{sec:radius}

\begin{table*}[!t]
\centering
\scriptsize
\setlength{\tabcolsep}{2.8pt}
\renewcommand{\arraystretch}{0.98}

\caption{\textbf{Sensitivity to the conflict-zone entry radius $r$.}
For each radius, columns report Base and full PAMR.
The default $r=2.5$\,m ($^\dagger$) corresponds to Tab.~1 of the main paper.
PAMR's precedence improvements persist across a broad range of radii.}
\label{tab:S-radius}

\begin{tabular}{ll*{12}{c}}
\toprule
& &
\multicolumn{2}{c}{2.0} &
\multicolumn{2}{c}{2.5$^\dagger$} &
\multicolumn{2}{c}{3.0} &
\multicolumn{2}{c}{3.5} &
\multicolumn{2}{c}{4.0} &
\multicolumn{2}{c}{4.5} \\
\cmidrule(lr){3-4}
\cmidrule(lr){5-6}
\cmidrule(lr){7-8}
\cmidrule(lr){9-10}
\cmidrule(lr){11-12}
\cmidrule(lr){13-14}
Dataset & Predictor
& Base & PAMR & Base & PAMR & Base & PAMR & Base & PAMR & Base & PAMR & Base & PAMR \\
\midrule

\multicolumn{14}{c}{\textbf{Precedence Coverage (PC $\uparrow$)}} \\
\midrule
AV1 & HiVT
& 39.9 & 42.7 & 84.4 & 86.2 & 90.0 & 91.7
& 93.8 & 96.2 & 95.2 & 97.3 & 95.2 & 97.9 \\
AV1 & HPNet
& 44.4 & 46.5 & 89.6 & 91.4 & 93.8 & 95.5
& 96.2 & 98.6 & 96.2 & 98.6 & 95.5 & 99.0 \\

AV2 & QCNet
& 38.9 & 39.9 & 62.5 & 64.3 & 74.5 & 77.0
& 79.2 & 81.6 & 81.3 & 83.5 & 84.9 & 87.2 \\
AV2 & SIMPL
& 14.9 & 15.4 & 27.2 & 27.8 & 36.5 & 37.7
& 43.4 & 44.5 & 46.2 & 47.7 & 55.3 & 57.3 \\

nuSc & LAformer
& 61.4 & 77.1 & 87.1 & 91.4 & 92.9 & 93.1
& 94.3 & 95.8 & 95.7 & 95.9 & 98.6 & 98.7 \\
nuSc & MTP
& 44.3 & 50.0 & 61.4 & 65.7 & 65.7 & 71.4
& 74.3 & 76.3 & 75.7 & 77.2 & 80.0 & 82.5 \\
nuSc & AgentFormer
& 41.4 & 55.7 & 74.3 & 80.0 & 81.4 & 81.8
& 85.7 & 87.1 & 90.0 & 91.4 & 92.9 & 94.3 \\

WOMD & HPTR
& 52.8 & 62.2 & 67.2 & 76.4 & 77.0 & 85.3
& 82.9 & 90.4 & 91.2 & 94.4 & 95.7 & 98.5 \\
WOMD & AutoBot
& 31.5 & 43.1 & 42.3 & 57.8 & 51.0 & 67.9
& 57.5 & 75.1 & 63.5 & 80.8 & 73.7 & 88.6 \\
WOMD & Wayformer
& 34.0 & 45.2 & 45.6 & 59.4 & 53.7 & 69.0
& 59.8 & 75.8 & 65.6 & 81.5 & 75.5 & 89.0 \\

\midrule
\multicolumn{14}{c}{\textbf{Order Collapse (OC $\downarrow$)}} \\
\midrule
AV1 & HiVT
& 91.5 & 43.5 & 90.8 & 45.2 & 91.7 & 37.4
& 94.6 & 31.2 & 96.1 & 25.0 & 94.0 & 15.1 \\
AV1 & HPNet
& 94.7 & 44.4 & 93.9 & 42.1 & 92.8 & 36.6
& 95.1 & 30.1 & 95.1 & 27.4 & 94.4 & 14.2 \\

AV2 & QCNet
& 99.0 & 9.7 & 95.7 & 4.2 & 96.8 & 1.9
& 96.7 & 1.9 & 96.8 & 2.0 & 96.7 & 21.6 \\
AV2 & SIMPL
& 98.1 & 13.0 & 93.7 & 8.7 & 95.1 & 7.4
& 95.0 & 4.8 & 94.9 & 4.3 & 95.3 & 24.3 \\

nuSc & LAformer
& 95.3 & 54.5 & 96.7 & 59.4 & 96.9 & 58.5
& 97.0 & 59.1 & 97.0 & 55.2 & 95.7 & 52.2 \\
nuSc & MTP
& 93.5 & 51.4 & 95.4 & 63.0 & 95.7 & 58.0
& 96.2 & 50.0 & 96.2 & 54.7 & 96.4 & 51.8 \\
nuSc & AgentFormer
& 100.0 & 70.0 & 100.0 & 66.7 & 100.0 & 68.4
& 100.0 & 63.9 & 100.0 & 62.5 & 100.0 & 59.1 \\

WOMD & HPTR
& 98.6 & 51.6 & 97.7 & 35.3 & 97.0 & 24.7
& 96.5 & 17.2 & 96.2 & 12.2 & 95.5 & 5.9 \\
WOMD & AutoBot
& 99.4 & 71.5 & 98.8 & 58.2 & 98.5 & 47.4
& 98.4 & 39.1 & 98.0 & 33.1 & 97.7 & 25.4 \\
WOMD & Wayformer
& 99.4 & 69.3 & 98.7 & 55.1 & 98.4 & 45.3
& 98.0 & 38.1 & 97.8 & 31.7 & 97.2 & 24.9 \\

\midrule
\multicolumn{14}{c}{\textbf{Bad-Winner Rate (BW $\downarrow$)}} \\
\midrule
AV1 & HiVT
& 74.0 & 59.7 & 27.3 & 23.5 & 18.3 & 17.6
& 14.5 & 13.4 & 11.3 & 10.0 & 9.7 & 7.4 \\
AV1 & HPNet
& 69.8 & 56.6 & 24.9 & 17.6 & 19.4 & 13.5
& 14.1 & 10.7 & 13.4 & 10.3 & 12.1 & 10.0 \\

AV2 & QCNet
& 71.9 & 62.0 & 51.8 & 41.2 & 38.7 & 30.3
& 34.0 & 26.2 & 30.9 & 24.2 & 25.0 & 20.7 \\
AV2 & SIMPL
& 91.3 & 85.3 & 82.2 & 75.2 & 73.7 & 67.4
& 68.3 & 61.5 & 65.3 & 58.8 & 56.6 & 49.5 \\

nuSc & LAformer
& 80.0 & 22.9 & 51.4 & 10.0 & 34.3 & 8.6
& 30.0 & 7.1 & 22.9 & 5.7 & 17.1 & 4.3 \\
nuSc & MTP
& 95.7 & 52.9 & 80.0 & 38.6 & 72.9 & 32.9
& 61.4 & 30.0 & 54.3 & 28.6 & 41.4 & 24.3 \\
nuSc & AgentFormer
& 92.9 & 47.1 & 78.6 & 24.3 & 68.6 & 22.9
& 52.9 & 17.1 & 40.0 & 14.3 & 30.0 & 11.4 \\

WOMD & HPTR
& 56.9 & 41.5 & 43.3 & 28.5 & 33.2 & 20.7
& 27.2 & 16.2 & 21.6 & 12.6 & 12.6 & 8.9 \\
WOMD & AutoBot
& 79.5 & 58.4 & 71.0 & 44.6 & 64.5 & 35.0
& 59.2 & 28.4 & 53.7 & 22.9 & 43.5 & 15.5 \\
WOMD & Wayformer
& 77.5 & 56.5 & 68.6 & 43.0 & 61.0 & 33.9
& 55.5 & 27.6 & 50.5 & 22.1 & 40.5 & 15.0 \\

\bottomrule
\end{tabular}
\end{table*}

We examine sensitivity to the spatial definition of zone entry by varying
$r$ from $2.0$ to $4.5$\,m around the default vehicle-scale value
$r=2.5$\,m.

Table~\ref{tab:S-radius} shows a consistent pattern across the tested radii.
As $r$ increases, the zone-entry criterion becomes spatially less restrictive;
accordingly, precedence coverage generally increases and bad-winner rate
decreases for both the base predictors and PAMR. Across the evaluated range,
PAMR consistently improves precedence coverage while reducing order collapse
and bad-winner rate relative to the corresponding base predictor. Although the
absolute metric values vary with the spatial definition of zone entry, the
relative improvements remain consistent. These results suggest that the main
conclusions are not sensitive to the particular choice of $r=2.5$\,m.

\section{Leave-One-Predictor-Out Transfer}
\label{sec:lopo}

We further evaluate whether PAMR can transfer to predictor outputs that are
entirely unseen during training. As a proof-of-concept, we conduct a
three-fold \emph{Leave-One-Predictor-Out} (LOPO) experiment on Argoverse~2
using QCNet, SIMPL, and DONUT. In each fold, both PAMR-Warp and PAMR-Select
are trained exclusively on outputs from the other two predictors and are
then applied to the held-out predictor without adaptation. Thus, no
trajectory modes produced by the held-out predictor are observed by either
PAMR component during training. We use the same hyperparameters as in the
main experiments.

\begin{table}[t]
\centering
\scriptsize
\setlength{\tabcolsep}{2.6pt}
\caption{\textbf{Leave-One-Predictor-Out transfer on Argoverse~2.}
For each fold, both PAMR components are trained only on the other two
predictors and evaluated on the held-out predictor without adaptation.
Values show Base $\rightarrow$ LOPO PAMR.}
\label{tab:lopo}
\begin{tabular}{lcccc}
\toprule
Held out & PC & OC & Acc$_1$ & minADE$_c$ \\
\midrule
QCNet
& 62.52$\rightarrow$64.27
& 95.73$\rightarrow$\textbf{5.27}
& 48.16$\rightarrow$\textbf{56.60}
& 1.451$\rightarrow$1.372 \\
SIMPL
& 27.18$\rightarrow$27.67
& 93.66$\rightarrow$\textbf{9.09}
& 17.77$\rightarrow$\textbf{24.47}
& 1.881$\rightarrow$1.784 \\
DONUT
& 84.27$\rightarrow$86.12
& 95.12$\rightarrow$\textbf{5.26}
& 66.41$\rightarrow$\textbf{71.94}
& 1.165$\rightarrow$1.100 \\
\bottomrule
\end{tabular}
\end{table}

LOPO substantially reduces order collapse for all three held-out predictors, bringing OC close to the levels obtained with predictor-specific PAMR training. Across the three folds, LOPO matches or exceeds the OC reduction achieved by predictor-specific training, despite neither PAMR component observing outputs from the target predictor during training.
The transferred models also improve Acc$_1$, PC, and minADE$_c$ over the corresponding unrepaired predictors in every fold. Together with the consistently low OC values, these results show that PAMR generalizes effectively to predictor outputs that were not observed during training, supporting its use as a predictor-agnostic precedence-repair module.

\section{Leave-One-Dataset-Out Transfer}
\label{sec:lodo}

We further test whether PAMR transfers jointly across unseen datasets and
predictor outputs through a leave-one-dataset-out (LODO) evaluation. In each
fold, PAMR-Warp and PAMR-Select are trained using the available train-split
predictor outputs from three datasets and are then applied, without adaptation,
to every evaluated predictor on the held-out fourth dataset. The held-out
dataset contributes no training or validation records and is not used for
dataset-specific hyperparameter tuning. We repeat this procedure with each of
Argoverse~1 (AV1), Argoverse~2 (AV2), nuScenes, and WOMD held out in turn.

Training is necessarily restricted to predictors for which train-split exports
are available: HiVT on AV1; QCNet, SIMPL, and DONUT on AV2; LAformer on
nuScenes; and HPTR on WOMD. Testing requires only validation-split predictions
and therefore covers all 11 predictors considered in our experiments. To avoid
overweighting datasets with more available training predictors, the pooled
training records are capped per dataset before sampling; in particular, the
three AV2 predictors jointly contribute the same maximum number of records as
each other source dataset. The architecture and hyperparameters are unchanged
across all four folds. PAMR operates on the same dataset-agnostic,
conflict-centered representation used throughout our experiments, and each
predictor retains its native number of modes.

\begin{table}[t]
\centering
\scriptsize
\caption{\textbf{Leave-one-dataset-out transfer.}
PAMR is trained only on the other three datasets and applied without adaptation
to all predictors of the held-out dataset. Values show Base $\rightarrow$ LODO
PAMR. Higher is better for PC and Acc$_1$; lower is better for OC.}
\label{tab:lodo}
\resizebox{\linewidth}{!}{
\begin{tabular}{llccc}
\toprule
Held-out & Predictor &
PC $\uparrow$ & OC $\downarrow$ & Acc$_1$ $\uparrow$ \\
\midrule
AV1 & HiVT
& 84.43$\rightarrow$86.16
& 90.76$\rightarrow$28.11
& 72.66$\rightarrow$72.32 \\
AV1 & HPNet
& 89.62$\rightarrow$91.35
& 93.94$\rightarrow$26.14
& 75.09$\rightarrow$77.51 \\
\midrule
AV2 & QCNet
& 62.52$\rightarrow$64.37
& 95.73$\rightarrow$43.24
& 48.16$\rightarrow$51.65 \\
AV2 & SIMPL
& 27.18$\rightarrow$27.77
& 93.66$\rightarrow$39.02
& 17.77$\rightarrow$20.29 \\
AV2 & DONUT
& 84.27$\rightarrow$86.21
& 95.12$\rightarrow$38.34
& 66.41$\rightarrow$72.04 \\
\midrule
nuSc & LAformer
& 87.14$\rightarrow$91.43
& 96.72$\rightarrow$53.12
& 48.57$\rightarrow$88.57 \\
nuSc & MTP
& 61.43$\rightarrow$65.71
& 95.35$\rightarrow$47.83
& 20.00$\rightarrow$61.43 \\
nuSc & AgentFormer
& 74.29$\rightarrow$77.14
& 100.00$\rightarrow$51.85
& 21.43$\rightarrow$74.29 \\
\midrule
WOMD & HPTR
& 67.18$\rightarrow$72.03
& 97.65$\rightarrow$45.00
& 56.69$\rightarrow$66.58 \\
WOMD & AutoBot
& 42.27$\rightarrow$44.51
& 98.77$\rightarrow$77.12
& 29.03$\rightarrow$41.66 \\
WOMD & Wayformer
& 45.59$\rightarrow$48.20
& 98.69$\rightarrow$71.96
& 31.42$\rightarrow$45.29 \\
\bottomrule
\end{tabular}}
\end{table}

Table ~\ref{tab:lodo} shows consistent transfer despite the complete exclusion of the target dataset during training. PC improves for all 11 predictors, while OC decreases in all 11 cases, with reductions ranging from 21.65 to 67.80 percentage points and a median reduction of 52.49 points. Acc$_1$ improves for 10 of the 11 predictors; the only exception is HiVT on AV1, where it remains essentially unchanged (72.66 to 72.32). Averaged across all 11 evaluations, PC increases by 2.63 points, OC decreases by 48.61 points, and Acc1 increases by 16.76 points.

\section{Cross-Domain Post-hoc Transfer}
\label{sec:cross_domain_posthoc}

We further evaluate PAMR under a stricter transfer setting in which the
base predictor itself is deployed outside its training domain. This
setting directly tests whether post-hoc precedence repair remains useful when
the upstream trajectory predictions are subject to dataset shift. We use an
AutoBot model trained on WOMD and apply it directly to the Argoverse~2 (AV2)
validation set. PAMR is then applied to these out-of-domain predictions without
modifying or retraining AutoBot.

We compare three PAMR training regimes for the same WOMD-trained AutoBot
predictions on AV2: (i) \emph{source-domain}, where PAMR is trained only on
WOMD; (ii) \emph{multi-source}, where PAMR is trained on AV1, nuScenes, and
WOMD while AV2 is completely held out; and (iii) \emph{target-domain}, where
PAMR is trained on AV2. We additionally report in-domain references using AutoBot trained on AV2, with and without PAMR. The architecture and hyperparameters of
PAMR are unchanged across training regimes.

The domain shift measurably degrades the geometric quality of the base
forecaster. Standard minADE increases from $4.898$ for the AV2-trained AutoBot
to $5.734$ for the WOMD-trained AutoBot, a $17.1\%$ degradation, while
minADE$_c$ increases from $4.775$ to $5.259$. Importantly, the severe
precedence failure persists under both in-domain and out-of-domain prediction:
the WOMD-trained AutoBot obtains PC $=32.06$, OC $=93.75$, and
Acc$_1=19.37$ on AV2.

\begin{table}[t]  
\centering  
\caption{\textbf{Cross-domain post-hoc transfer on AV2.}  
AutoBot$_{\mathrm{WOMD}}$ denotes a base predictor trained exclusively on  
WOMD and deployed directly on AV2. PAMR$_{\mathrm{WOMD}}$ is likewise trained  
only on WOMD, so neither component has seen AV2 during training. The  
multi-source model is trained on AV1, nuScenes, and WOMD, excluding AV2.  
The AutoBot$_{\mathrm{AV2}}$ rows provide fully in-domain references.}  
\label{tab:cross_domain_posthoc}  
\resizebox{\linewidth}{!}{  
\begin{tabular}{llccc}  
\toprule  
Base predictor & PAMR training data &  
PC $\uparrow$ & OC $\downarrow$ & Acc$_1$ $\uparrow$ \\  
\midrule  
AutoBot$_{\mathrm{AV2}}$  
& None  
& 34.81  
& 94.63  
& 18.88 \\  
AutoBot$_{\mathrm{AV2}}$  
& AV2  
& \textbf{37.86}  
& \textbf{10.22}  
& \textbf{32.65} \\  
\midrule  
AutoBot$_{\mathrm{WOMD}}$  
& None  
& 32.06  
& 93.75  
& 19.37 \\  
AutoBot$_{\mathrm{WOMD}}$  
& WOMD  
& \textbf{36.38}  
& 29.34  
& \textbf{31.56} \\  
AutoBot$_{\mathrm{WOMD}}$  
& AV1 + nuScenes + WOMD  
& 36.18  
& 50.78  
& 27.63 \\  
AutoBot$_{\mathrm{WOMD}}$  
& AV2  
& 35.69  
& \textbf{15.67}  
& 30.19 \\  
\bottomrule  
\end{tabular}}  
\end{table}

As shown in Table~\ref{tab:cross_domain_posthoc}, PAMR remains effective even
when neither PAMR nor the base predictor has been trained on the target
dataset. Applying PAMR$_{\mathrm{WOMD}}$ to
AutoBot$_{\mathrm{WOMD}}$ predictions on AV2 increases PC from $32.06$ to
$36.38$, reduces OC from $93.75$ to $29.34$, and increases Acc$_1$ from
$19.37$ to $31.56$. Notably, the
resulting Acc$_1$ nearly reaches the fully in-domain
AutoBot$_{\mathrm{AV2}}$+PAMR$_{\mathrm{AV2}}$ reference ($31.56$ vs.\
$32.65$), despite neither component receiving AV2 training data.

The source-domain PAMR also remains competitive with the target-domain and
multi-source variants, despite receiving no AV2 training data.

These results highlight a practical advantage of the post-hoc formulation.
PAMR can accompany an already-trained forecaster into an unseen deployment
domain and improve the structure and ranking of its multimodal predictions
without modifying or retraining the underlying predictor. The experiment does
not suggest that PAMR solves geometric domain adaptation---the WOMD-trained
AutoBot remains geometrically less accurate on AV2---but instead shows that
precedence repair remains effective even when the upstream forecaster itself is
operating out of domain.

\end{document}